%% file: main.tex
\pdfoutput=1
\documentclass{article}

\usepackage{longcat_style}
\usepackage{times}
\usepackage{latexsym}
\ifdefined\pdfinfoomitdate\pdfinfoomitdate=1\fi
\ifdefined\pdftrailerid\pdftrailerid{}\fi

\usepackage{iftex}
\ifPDFTeX
  \usepackage[utf8]{inputenc}
  \usepackage[T1]{fontenc}
  \usepackage{inconsolata}
\fi
\usepackage{microtype}
\usepackage{graphicx}

\usepackage{wrapfig}

\usepackage{placeins}
\usepackage{amsmath,amssymb,amsthm}
\usepackage{booktabs}
\usepackage{multirow}
\usepackage{xcolor}
\usepackage{colortbl}
\usepackage{natbib}
\usepackage{caption}
\DeclareCaptionLabelSeparator{pipe}{ | }
\usepackage{hyperref}

\definecolor{kvblue}{HTML}{1D4ED8}
\definecolor{bandgray}{HTML}{F1F3F5}
\hypersetup{
  colorlinks=true,
  linkcolor=kvblue,
  urlcolor=kvblue,
  citecolor=kvblue,
  pdftitle={Bifocal: Decoupled Near-Private and Far-Shared KV Drafting for Long-Context Speculative Decoding},
  pdfauthor={Jikai Wang, Mingliang Zhang, Haolin Chu, Zixv Jiang, Tianyu Liu, Jianchao Tan, Jiacheng Li, Xuhao Lu, Jiaqi Zhang, Kefeng Zhang, Yuchen Xie, Xunliang Cai}
}

\newcommand{\method}{\textsc{Bifocal}}
\newcommand{\anchor}{\textsc{Bifocal-Anchor}}

\title{\method{}: Decoupled Near-Private and Far-Shared KV\\
Drafting for Long-Context Speculative Decoding}

\author{
  Jikai Wang, Mingliang Zhang, Haolin Chu, Zixv Jiang, Tianyu Liu, Jianchao Tan\thanks{Corresponding author.} \\[5pt]
  \textbf{Jiacheng Li, Xuhao Lu, Jiaqi Zhang, Kefeng Zhang, Yuchen Xie, Xunliang Cai} \\[10pt]
  {\large\textbf{Meituan LongCat Team}} \\[-6pt]
}

\renewcommand{\headeright}{\raisebox{-0.15\height}{\includegraphics[height=1.05em]{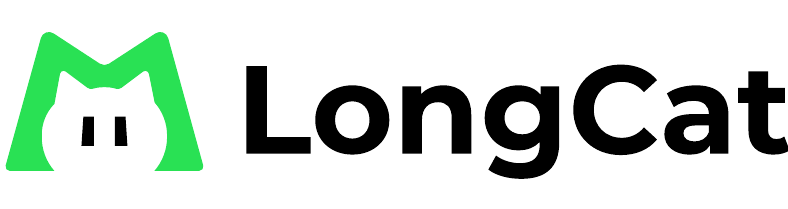}}}
\renewcommand{\shorttitle}{Bifocal: Decoupled Near-Private and Far-Shared KV Drafting}

\begin{document}
\maketitle

\setcounter{footnote}{0}

\input{sections/00_abstract}
\input{sections/01_introduction}
\input{sections/related}
\input{sections/02_setup_method}
\input{sections/03_experiments}
\input{sections/04_analysis}
\input{sections/05_conclusion}

\bibliographystyle{acl_natbib}
\bibliography{custom}

\clearpage
\appendix
\input{sections/06_appendix_bifocal}

\end{document}

%% file: sections/00_abstract.tex
\begin{abstract}
Speculative decoding accelerates large language model inference by pairing a lightweight drafter with parallel target verification. In long-context scenarios, high acceptance depends on distant context, creating a memory--context trade-off: $O(1)$ sliding-window drafters discard long-range evidence, whereas full-history drafters maintain an $O(L)$ key--value (KV) cache that crowds out concurrent GPU requests or requires host offloading.
To resolve this trade-off, we introduce \method{}, which keeps an $O(1)$ private ring for nearby tokens and reads distant KV directly from the target cache using one target layer as a parameter-free selector.
For multi-head latent attention (MLA) targets, an MLA \method{} drafter shares one compressed layout across near and far states. However, MLA drafting can increase compute-bound overhead at large batch sizes, and unaligned near--far KV mixing works only on MLA targets: on grouped-query attention (GQA) targets, combining independent private and target KV in one softmax starves final-layer far attention. To enable GQA drafting, we introduce \anchor{}, which aligns near and far subspaces via learned local residuals on the target KV basis.
At $128\text{K}$ tokens, both designs cut private draft KV by over $99.6\%$ without host offload.
On LongCat-Flash-Lite, \method{} achieves the highest acceptance across five long-context retrieval and agent benchmarks and serves $96$ concurrent $64\text{K}$--$128\text{K}$ requests faster than host-offloaded HiDraft.
On Qwen3-4B/8B, \anchor{} delivers strong long-context acceptance across eight benchmarks and higher concurrent $128\text{K}$ inference efficiency.
\end{abstract}

%% file: sections/01_introduction.tex
\vspace{6pt} \section{Introduction}
\label{sec:intro}

\begin{wrapfigure}[18]{r}{0.41\textwidth}
\vspace{-16pt}
\setlength{\abovecaptionskip}{3pt}
\centering
\includegraphics[width=\linewidth]{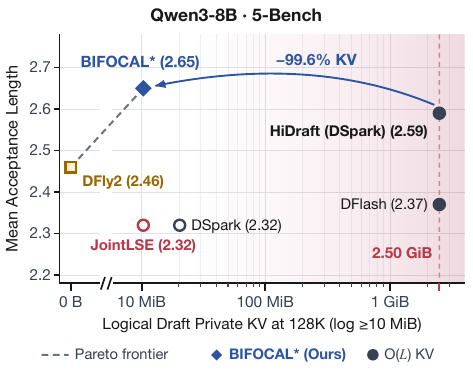}
\caption{Mean acceptance length on Qwen3-8B 5-Bench vs.\ private draft KV per $128\text{K}$ request (GPU or host). The dashed frontier connects DFly2 and \anchor{}, dominating full-history HiDraft (DSpark) in acceptance and private KV.}
\label{fig:pareto}
\vspace{-10pt}
\end{wrapfigure}

Speculative decoding achieves lossless decoding acceleration by combining a lightweight draft model with parallel target verification \citep{leviathan2023fast,chen2023accelerating}. Block diffusion \citep{chen2026dflash} and Markov conditioning \citep{dspark2026} raise the tokens committed per verification round, yet long contexts turn drafter KV storage into a serving bottleneck. For a Qwen3-8B target \citep{yang2025qwen3}, a five-layer BF16 grouped-query attention (GQA) drafter ($8$ KV heads of dimension $128$) stores $2.50$\,GiB per $128\text{K}$ request ($13.9\%$ of Qwen3-8B's $18.0$\,GiB target KV). When a target compresses its own KV via multi-head latent attention (MLA) or hybrid linear layers---such as LongCat-Flash-Lite ($68.5$B-A$3$B, $3.94$\,GiB target KV at $128\text{K}$; \citealp{liu2026longcatflashlite})---a full private draft cache consumes an even larger share of serving memory. On highly compressed hybrid architectures, a full-history draft cache can even surpass the target's own state while adding linear draft KV initialization latency after prefill.

Existing drafters leave a gap between bounded memory and distant retrieval. Sliding-window attention \citep{hidraft2026} and attention sinks \citep{xiao2024streamingllm} fix memory at $O(1)$ but discard intermediate evidence. Target-reuse methods either attend across the full prefix \citep{du2024glide,longspec2025} or, as in DFly2 \citep{dflytwo2026}, drop private local KV and rely solely on frozen target states even for recent tokens. By contrast, HiDraft \citep{hidraft2026} applies training-free retrieval over its own full $O(L)$ draft history; keeping that bank on GPU crowds out concurrent requests, while offloading it to host DRAM adds pinned-memory overhead and per-round host-to-device transfers.

\begin{figure}[t]
\centering
\includegraphics[width=\textwidth]{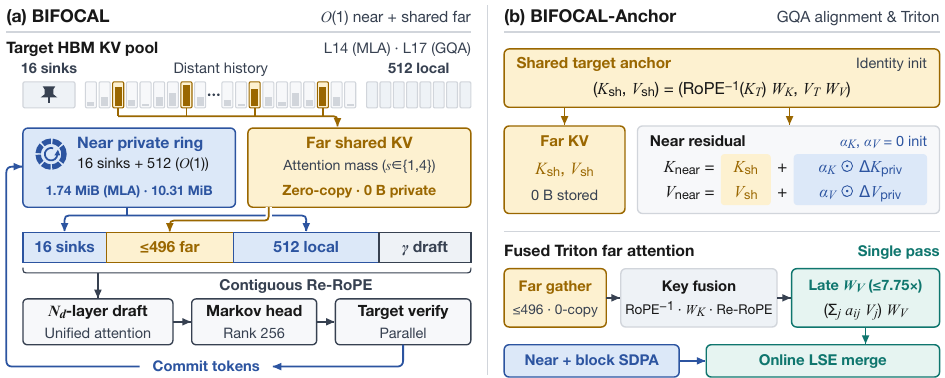}
\caption{(a) \method{} combines a private ring of $16$ sinks and $512$ recent tokens with up to $496$ distant target slots; the Markov head follows DSpark \citep{dspark2026}. (b) \anchor{} adds zero-initialized local residuals to target KV, and a fused Triton kernel merges near and far attention.}
\label{fig:teaser}
\end{figure}

We propose \method{} to decouple near-field and far-field drafting inside one softmax (Figure~\ref{fig:teaser}a). An $O(1)$ private ring holds $16$ attention sinks and $512$ recent tokens, while attention mass from one target layer selects up to $496$ distant slots read in place from target GPU memory; caching recent selection signals or selected indices keeps selection overhead low across rounds. On MLA targets, an MLA drafter lets near and far states directly share one compressed latent cache ($1.74$\,MiB/request). However, MLA drafting can increase compute-bound overhead at large batch sizes, and mixing unaligned private near KV with frozen target KV works only on MLA targets: on GQA targets, combining independent private projections with frozen target KV starves distant keys, with gate-free \textsc{JointLSE} assigning only $1.23\%$ (4B) and $4.19\%$ (8B) of final-layer mass to far slots on 5-Bench. \anchor{} aligns near and far subspaces via learned local residuals on the target basis (Figure~\ref{fig:teaser}b), fixing private KV at $10.31$\,MiB/request (a $99.6\%$ reduction at $128\text{K}$; Figure~\ref{fig:pareto}). A fused Triton kernel merges both branches online while bounding private storage cuts $128\text{K}$ draft KV initialization latency by over $30\times$. Across LongCat-Flash-Lite and Qwen3-4B/8B, \method{} surpasses sliding-window drafters and DFly2 in long-context acceptance and outperforms both DFly2 and full-history training-free HiDraft in concurrent serving throughput.

\vspace{4pt} Our main contributions are summarized as follows:
\begin{itemize}\setlength{\itemsep}{5pt}\setlength{\parskip}{0pt}\setlength{\topsep}{4pt}
\item \textbf{Decoupled Near-Private and Far-Shared Drafting (\method{}).} We introduce a bounded-memory drafting architecture that pairs an $O(1)$ private ring for nearby tokens with sparse, zero-copy target KV selected by a single target layer inside one compact Re-RoPE softmax. Unlike full-history private drafters or full-prefix target cross-attention, \method{} keeps both private KV storage and draft attention width strictly $O(1)$ across MLA and GQA targets, cutting $128\text{K}$ private storage by $99.6\%$--$99.9\%$ without host offload, while a fixed-size signal ring on sparse targets and refresh-stride ($s$) index reuse on dense targets avoid rescanning the prefix.
\item \textbf{Subspace Alignment and Fused Kernel for GQA (\anchor{}).} We identify final-layer far-attention collapse in naive dual-source GQA drafters and introduce \anchor{}, which learns zero-initialized local residuals on the inverse-RoPE, per-head-adapted target KV basis. A fused Triton kernel executes register-level key transformation, late value projection, and online log-sum-exp merging $13.3\times$ faster than pinned host-DRAM KV transfers.
\item \textbf{Concurrency-Preserving Long-Context Serving Results.} We characterize draft-to-target KV inversion on compressed and hybrid targets and evaluate \method{} across MLA (LongCat-Flash-Lite) and GQA (Qwen3-4B/8B) targets. Across eight long-context benchmarks and $64\text{K}$--$128\text{K}$ concurrent serving, \method{} preserves full AR concurrency while delivering strong acceptance and higher end-to-end serving efficiency.
\end{itemize}

%% file: sections/related.tex
\section{Related Work}
\label{sec:related}

\paragraph{Speculative drafting and verification.}
Speculative decoding accelerates autoregressive generation by proposing multiple candidate tokens with a lightweight drafter and verifying them in parallel against the target model. Early designs improve proposal quality through multi-token heads in Medusa \citep{cai2024medusa} or feature-level autoregression in EAGLE and EAGLE-3 \citep{li2024eagle,li2025eagle3}. More recent block-parallel drafters generate an entire proposal block in a single forward pass: DFlash \citep{chen2026dflash} applies block diffusion over masked slots, while DSpark \citep{dspark2026} adds lightweight Markov conditioning to sharpen joint block proposals. In parallel, orthogonal lines of work improve the drafting--verification loop by reusing the verifier for drafting in SoloSpec \citep{solospec2026}, dynamically adjusting draft and verification budgets \citep{budgetspec2026}, pruning draft experts in LuckySpec \citep{luckyspec2026}, or extending speculative trees in PivotDraft \citep{pivotdraft2026}. Complementary to these verification and scheduling advances, \method{} keeps target verification fixed and bounds drafter KV memory and attention width on long contexts.

\paragraph{Long-context KV compression and private-history drafters.}
General long-context serving bounds target KV via attention sinks in StreamingLLM \citep{xiao2024streamingllm}, token eviction in H2O and SnapKV \citep{zhang2023h2o,li2024snapkv}, sparse attention in Quest, NSA, and LIGER \citep{tang2024quest,yuan2025nsa,liger2026}, or host offloading in ShadowKV \citep{sun2025shadowkv}. In speculative decoding, self-speculative methods such as \textsc{TriForce} \citep{sun2024triforce} and \textsc{MagicDec} \citep{sadhukhan2025magicdec} draft with the full target under sparse KV, whereas dedicated lightweight drafters parallelize token blocks but still incur $O(L)$ private draft KV. Among private-history drafters, \textsc{HiDraft} \citep{hidraft2026} retrieves pages via target attention mass from GPU or host-offloaded $O(L)$ draft KV, \textsc{MASW} \citep{masw2026} compresses private memory, and contemporaneous \textsc{DSparse} \citep{dsparse2026} trains a block-shared indexer with position reindexing to cut read bandwidth while retaining $O(L)$ GPU private KV plus index keys. In contrast, \method{} eliminates linear private storage and host offloading by reading distant KV directly from the target cache.

\paragraph{Target-KV reuse and subspace alignment.}
A complementary line of drafters avoids duplicating distant history by reading target states directly. \textsc{GliDe} \citep{du2024glide} and \textsc{LongSpec} \citep{longspec2025} attend across the full $O(L)$ target prefix via cross-attention without sparse selection. \textsc{DFly2} \citep{dflytwo2026} shares target history directly across layers without maintaining private local KV, and \textsc{LinearSpec} \citep{wang2026linearspec} extends state reuse to hybrid vision--language targets. Combining private draft representations with frozen target KV, however, introduces a representation-alignment challenge: on autoregressive EAGLE-3 \citep{li2025eagle3} drafters, \textsc{KVShot} \citep{kvshot2026} observed gate starvation when mixing hidden states with KV caches. In block-diffusion GQA drafters, we observe final-layer far-attention collapse even under gate-free \textsc{JointLSE}. \method{} resolves this trade-off by pairing sparse, target-selected far reads with shared-anchored near residuals, and reindexes selected positions contiguously under RoPE \citep{su2024roformer} and YaRN \citep{peng2023yarn}, following the contiguous reindexing strategy used by VistaSpec \citep{vistaspec2026} for retained turns.

%% file: sections/02_setup_method.tex
\section{Method}
\label{sec:method}

\subsection{Near-Private and Far-Shared Drafting}
Consider a frozen autoregressive target $\mathcal{T}$ on length-$L$ sequences paired with an $N_d$-layer parallel block-diffusion drafter $\mathcal{D}$.
In each round, the drafter takes a block $\mathcal{B}_{\text{draft}}$ of $\gamma$ tokens consisting of a pending anchor at position $t$ outside the committed prefix $[0,t)$ and $\gamma-1$ masked slots \citep{chen2026dflash}. Following DSpark \citep{dspark2026}, proposals can optionally be refined with a lightweight rank-$r$ Markov head.
\method{} partitions the drafter's attended context into three disjoint groups (near ring, shared far slots, and draft block) inside one softmax (Figure~\ref{fig:teaser}a):
\begin{equation}
\mathcal{C}_t = \underbrace{\mathcal{S}_{\text{sink}} \cup \mathcal{W}_{\text{local}}}_{\text{Near } O(1)\,(\le N_{\text{near}})}
\cup
\underbrace{\mathcal{R}_{\text{far}}}_{\text{Far }(\le N_{\text{far}})}
\cup
\underbrace{\mathcal{B}_{\text{draft}}}_{\gamma\text{ draft}},
\end{equation}
where $N_{\text{near}} = N_{\text{sink}} + N_{\text{loc}}$ is fixed independently of $L$.

\paragraph{Near-field $O(1)$ ring.}
The first $N_{\text{sink}}$ committed positions ($p < N_{\text{sink}}$) stay in $\mathcal{S}_{\text{sink}}$ \citep{xiao2024streamingllm}; every later position $p \ge N_{\text{sink}}$ overwrites slot $N_{\text{sink}} + ((p - N_{\text{sink}}) \bmod N_{\text{loc}})$ in place, keeping the valid near count at $\min(t, N_{\text{near}})$ and fixing private GPU memory at $N_{\text{near}}$ slots for any $L$.
After verification accepts $k \in [0, \gamma-1]$ proposals, the pending anchor plus the $k$ accepted tokens (up to $\gamma$ rows, with rejected and post-EOS rows masked) commit into the ring via a captured $\gamma$-row append, while the target correction or bonus token becomes the next pending anchor (see Appendix~\ref{app:impl}).

\paragraph{Far-field zero-copy target reads.}
For $t \le N_{\text{near}}$, $\mathcal{R}_{\text{far}} = \emptyset$.
For $t > N_{\text{near}}$, the eligible distant positions are $[N_{\text{sink}},\, t - N_{\text{loc}})$. A designated target signal layer $\ell_{\text{sig}}$ scores distant history by summing causal attention mass across query heads and up to $q$ recent committed queries.
Depending on the target KV layout, selection ranks either fixed-size pages of $P$ tokens starting at $N_{\text{sink}}$ (taking top-ranked pages and trimming the lowest-ranked page to fit $N_{\text{far}}$) or individual eligible tokens directly, breaking ties by source position.
The drafter reads up to $N_{\text{far}}$ selected slots in chronological order directly from $\mathcal{T}$'s GPU KV pool without storing a private copy.
On dense targets, scoring $q$ queries scans the eligible prefix at $\Theta(qL)$ cost per head, while private KV storage and draft attention width stay strictly bounded.
Contiguous Re-RoPE \citep{su2024roformer,peng2023yarn} over $[\mathcal{S}_{\text{sink}}, \mathcal{R}_{\text{far}}, \mathcal{W}_{\text{local}}, \mathcal{B}_{\text{draft}}]$ yields a compact window of at most $N_{\text{near}} + N_{\text{far}} + \gamma$ slots.

\paragraph{Incremental retrieval-signal ring.}
When the signal layer $\ell_{\text{sig}}$ uses sparse attention over at most $K_{\text{idx}}$ keys per query, each request keeps a $q$-slot ring buffer storing each recent committed query's selected key indices and head-summed attention weights ($O(q K_{\text{idx}})$ memory).
After each verification round, only the newly committed tokens ($\le \gamma$) compute and overwrite their entries at $p \bmod q$; older entries in the $q$-query window are reused directly.
Far selection then aggregates scores over these $q K_{\text{idx}}$ cached entries within $[N_{\text{sink}},\, t - N_{\text{loc}})$, cutting exact per-round ($s=1$) scoring from $\Theta(qL)$ to $O(q K_{\text{idx}})$.

\paragraph{Cached far-page selection (refresh stride $s$).}
On dense targets, scoring all $q$ queries scans the prefix at $\Theta(qL)$ cost.
To amortize this cost, each request caches its selected far-index list $\mathcal{R}_{\text{far}}$ (at most $N_{\text{far}}$ integers) and refreshes it every $s$ verification rounds (see Section~\ref{sec:analysis} and \hyperref[tab:s4_appendix]{Appendix~\ref*{app:longcat}}), reducing average scoring cost to $\Theta(qL/s)$.
Because $t$ grows monotonically, any position $i \in \mathcal{R}_{\text{far}}$ selected at step $t_0$ still satisfies $N_{\text{sink}} \le i < t_0 - N_{\text{loc}} \le t - N_{\text{loc}}$ on later rounds, so reusing $\mathcal{R}_{\text{far}}$ stays disjoint from the near ring and keeps chronological order without re-filtering.

\subsection{Far Attention on GQA}
On targets using multi-head latent attention (MLA) with compressed latent dimension $d_{\text{lat}}$, an $N_d$-layer MLA drafter maps fused hidden states directly into the target's compressed latent layout, so near and far latents enter a single softmax with $O(N_d N_{\text{near}} d_{\text{lat}})$ private storage.
While MLA minimizes KV traffic, attending over its wider latent dimension $d_{\text{lat}}$ across $B\gamma$ parallel draft queries per round increases attention FLOPs and can aggravate compute-bound drafting overhead at large batch sizes $B$; moreover, directly mixing private near KV and target far KV without alignment works only in MLA targets' shared compressed latent space, whereas GQA targets store per-head $(K,V)$ caches whose subspaces do not match independently learned private draft projections. Supporting GQA-based \method{} drafting therefore requires aligning target $(K,V)$ states with private near KV.

On GQA targets, each draft layer $\ell \in \{0,\dots,N_d-1\}$ pairs with a frozen target layer $m_\ell$, while the drafter learns independent private KV projections for the $N_{\text{near}}$ near slots.
When combining this unanchored private near KV with selected far target KV (mapped through learned far-branch projections), two natural fusion baselines fail to sustain distant retrieval.
\textbf{SepGate} computes two separate softmax attentions---over the near-plus-block region ($O_n$) and the far region ($O_f$)---and adds the far output via a learned $\tanh$ residual gate ($O = O_n + \tanh(g)\odot O_f$).
\textbf{JointLSE} removes the branch gate and normalizes both regions inside a single joint softmax by merging their log-normalizers ($Z = \operatorname{logaddexp}(\Lambda_n, \Lambda_f)$), while keeping near KV in its unanchored private subspace.
Even without a gate, JointLSE assigns minimal mass to distant keys in the final draft layer (Figure~\ref{fig:lockin}), rendering target-layer selection nearly ineffective (Section~\ref{sec:analysis}).
One explanation is that early supervision favors local keys: raising the near-plus-block log normalizer $\Lambda_n$ relative to the far normalizer $\Lambda_f$ suppresses the far attention share $\sigma(\Lambda_f - \Lambda_n)$.

\subsection{Shared-Anchored Residual Fusion}
To align near and far slots on GQA targets, \anchor{} anchors near KV on the target basis (Figure~\ref{fig:teaser}b).
Using row vectors, for draft layer $\ell \in \{0,\dots,N_d-1\}$ paired with target layer $m_\ell$, we apply inverse RoPE (inverting source position and YaRN amplitude; \citealp{peng2023yarn}) to target keys and project via per-head adapters $W_K^{(\ell)}, W_V^{(\ell)} \in \mathbb{R}^{H_{\text{kv}} \times d \times d}$ initialized to $I_d$ (omitting an extra $V$-RMSNorm to preserve step-$0$ value norms):
\begin{equation}
K_{\text{sh}}^{(\ell)} = \text{RoPE}^{-1}(K_{\mathcal{T}}^{(m_\ell)}) W_K^{(\ell)},\;
V_{\text{sh}}^{(\ell)} = V_{\mathcal{T}}^{(m_\ell)} W_V^{(\ell)}.
\end{equation}
We compute the projected states for $i \in \mathcal{R}_{\text{far}}$ on demand. For near positions $j \in \mathcal{S}_{\text{sink}} \cup \mathcal{W}_{\text{local}}$ we store
\begin{align}
K_{\text{near}, j}^{(\ell)} &= K_{\text{sh}, j}^{(\ell)} + \alpha_K^{(\ell)} \odot \Delta K_{\text{priv}, j}^{(\ell)}, \\
V_{\text{near}, j}^{(\ell)} &= V_{\text{sh}, j}^{(\ell)} + \alpha_V^{(\ell)} \odot \Delta V_{\text{priv}, j}^{(\ell)},
\end{align}
where $\Delta K_{\text{priv}}, \Delta V_{\text{priv}}$ project from fused draft hidden states and $\alpha_K^{(\ell)}, \alpha_V^{(\ell)}$ are zero-initialized FP32 scales (either per-channel in $\mathbb{R}^{H_{\text{kv}}\times d}$ or per-head in $\mathbb{R}^{H_{\text{kv}}}$ broadcast along $d$).

\paragraph{Zero-initialized alignment and fused attention.}
At step $0$, $W_K = W_V = I_d$ and $\alpha_K = \alpha_V = 0$ place near and far keys in one target-aligned frame, allowing end-to-end training of the local residuals alongside the shared adapters. The $N_{\text{near}}$ fused near slots fix private storage at $O(N_d N_{\text{near}} H_{\text{kv}} d)$ independently of $L$; zeroing the residual branch ($\alpha_K = \alpha_V = 0$) at inference isolates the shared basis while keeping the same ring.
Our fused Triton kernel gathers far target slots, applies $\text{RoPE}^{-1}$, $W_K$, and compact Re-RoPE in registers, computes branch-normalized far output $O_f$ and natural-log normalizer $\Lambda_f$ with late value projection $\sum_j a_{ij}(V_j W_V) = (\sum_j a_{ij} V_j) W_V$, and merges with near+block SDPA $(O_n, \Lambda_n)$ via
\begin{equation}
\begin{aligned}
O &= e^{\Lambda_n - Z} O_n + e^{\Lambda_f - Z} O_f, \\
Z &= \operatorname{logaddexp}(\Lambda_n, \Lambda_f),
\end{aligned}
\end{equation}
returning $O_n$ directly when $\mathcal{R}_{\text{far}} = \emptyset$ (see Appendix~\ref{app:impl}).

%% file: sections/03_experiments.tex
\section{Experiments}
\label{sec:experiments}

\begin{table}[t]
\centering \setlength{\belowcaptionskip}{4pt} \caption{Experimental results on LongCat-Flash-Lite (DP8 attention and EP8 on eight GPUs). \textbf{Mean Accept.} reports single-request mean acceptance length on 5-Bench. \textbf{Cluster Decode tok/s ($\times$AR)} reports eight-GPU decode throughput and speedup over Target AR at pool fraction $0.50$ with zero retractions: \textbf{5-Bench-64} uses matched concurrency ($B=48$ for all methods), and \textbf{PublicLong-64} ($64\text{K}$--$128\text{K}$) uses each method's largest sustainable batch ($B=72$ for GPU HiDraft due to KV page limits; $B=96$ for Target AR, DFlash, DFly2, \method{}, and Host HiDraft). Bold marks the best value per column and underlining the best bounded method. Draft KV is logical private storage per $128\text{K}$ request ($^\ddagger$pinned host DRAM plus $20.00$\,MiB GPU staging). \hyperref[tab:s4_appendix]{Appendix~\ref*{app:longcat}} compares $s=1$ (default) with $s=4$.}
\label{tab:longcat3b} \small 
\renewcommand{\arraystretch}{1.00}
\setlength{\tabcolsep}{4.5pt}
\begin{tabular*}{\textwidth}{@{\extracolsep{\fill}}llcccc@{}}
\toprule
\multirow{2}{*}[-2pt]{\textbf{Method}} & \multirow{2}{*}[-2pt]{\textbf{Attn.}} & \textbf{Mean Accept.} & \multicolumn{2}{c}{\textbf{Cluster Decode tok/s ($\times$AR)}} & \multirow{2}{*}[-2pt]{\textbf{Draft KV}} \\
\cmidrule(lr){3-3}\cmidrule(lr){4-5}
 & & \textbf{5-Bench} & \textbf{5-Bench-64} & \textbf{PublicLong-64} & \\
\midrule
Target AR & --- & 1.00 & 4{,}419.62 (1.00$\times$) & 7{,}670.30 (1.00$\times$) & --- \\
\midrule
DFlash & GQA(SWA) & 3.77 & 7{,}224.73 (1.63$\times$) & 10{,}651.81 (1.39$\times$) & $20.31$\,MiB \\
DFly2 & MLA(Sh.) & 5.40 & 8{,}029.94 (1.82$\times$) & 11{,}712.95 (1.53$\times$) & --- \\
\textbf{\method{}} & MLA(Hyb.) & \textbf{\underline{5.64}} & \textbf{\underline{8{,}980.39} (2.03$\times$)} & \textbf{\underline{12{,}553.88} (1.64$\times$)} & $1.74$\,MiB \\
\midrule
HiDraft (DFlash, GPU) & GQA(Retr.) & 5.51 & 8{,}371.55 (1.89$\times$) & 11{,}062.64 (1.44$\times$) & \textcolor{kvblue}{$2.50$\,GiB} \\
HiDraft (DFlash, Host) & GQA(Retr.) & 5.51 & 7{,}576.29 (1.71$\times$) & 11{,}090.30 (1.45$\times$) & \textcolor{kvblue}{$2.50$\,GiB$^\ddagger$} \\
\bottomrule
\end{tabular*} \vspace{-6pt} \end{table} \subsection{Experimental Setup} \paragraph{Models and training.}

Across all targets, \method{} uses $N_{\text{sink}}=16$, $N_{\text{loc}}=512$ ($N_{\text{near}}=528$), and $N_{\text{far}}=496$ (compact Re-RoPE window $\le 1{,}024+\gamma$), with default refresh stride $s=1$ ($s=4$ evaluated in Section~\ref{sec:analysis} and \hyperref[tab:s4_appendix]{Appendix~\ref*{app:longcat}}).
For \textbf{LongCat-Flash-Lite} (68.5B-A3B, MLA with sparse attention; \citealp{liu2026longcatflashlite}), all drafters are trained from random initialization on packed $128\text{K}$-token sequences with draft block size $\gamma=8$. Our three-layer MLA drafter ($N_d=3$, $d_{\text{lat}}=512+64$, $1.74$\,MiB/request in BF16) consumes features from layers $\{10,12,13\}$ and ranks $P=64$-token pages via target layer $14$ ($\ell_{\text{sig}}=14$) over up to $q=8$ recent committed queries, while DFlash uses a five-layer GQA sliding-window drafter. We serve on eight GPUs with production DP8 attention and EP8 ($\text{attn\_tp}=1$); Table~\ref{tab:mla_ablation} retains TP8 for architectural ablations (differing slightly in $\tau$ from DP8+EP8 due to reduction order).

For \textbf{Qwen3-4B and 8B} \citep{yang2025qwen3}, five draft layers ($N_d=5$, $H_{\text{kv}}=8$, $d=128$, $10.31$\,MiB/request in BF16) pair with target layers $m_\ell \in \{1,9,17,25,33\}$ using token-level selection at target layer $17$ ($\ell_{\text{sig}}=17$) across $32$ query heads, draft block size $\gamma=16$, and a rank-$256$ Markov head ($r=256$); residual scales $\alpha_K^{(\ell)},\alpha_V^{(\ell)}$ are per-channel ($\mathbb{R}^{H_{\text{kv}}\times d}$) on 4B and per-head ($\mathbb{R}^{H_{\text{kv}}}$) on 8B. We disable thinking and apply YaRN \citep{peng2023yarn} with factor $4$ beyond $32\text{K}$, while bounded drafters use compact Re-RoPE. All Table~\ref{tab:qwen8b} and Table~\ref{tab:causal} drafters on each target are trained from random initialization under a matched schedule on a mixture of filtered PerfectBlend \citep{xu2024perfectblend} trajectories and regenerated LongAlign-10k \citep{bai2024longalign} documents ($8\text{K}$--$64\text{K}$ tokens, $32.4\%$ of training tokens).

\paragraph{Baselines and notation.}
We compare \textbf{DFlash} \citep{chen2026dflash} (full private history on Qwen3; $1{,}040$-slot window on LongCat-Flash-Lite), \textbf{DSpark} \citep{dspark2026} ($1{,}040$-slot window), \textbf{DFly2} \citep{dflytwo2026} (shared target KV), and training-free \textbf{HiDraft} \citep{hidraft2026}. Following HiDraft's training-free design, \textbf{HiDraft (DFlash)} applies layer-$14$ retrieval directly to the frozen DFlash weights on LongCat-Flash-Lite, and \textbf{HiDraft (DSpark)} applies layer-$17$ retrieval directly to each Qwen3 target's frozen DSpark weights with no additional training. Tables denote \anchor{} by \method{}$^\ast$. On LongCat-Flash-Lite (Table~\ref{tab:longcat3b}), no method uses a Markov head; on Qwen3, all methods except DFlash use a rank-$256$ Markov head.

\paragraph{Benchmarks and evaluation.}
We report mean acceptance length ($\tau$) and decode throughput; unless otherwise noted, evaluations use greedy decoding ($T=0$, with sampling results in Appendix~\ref{app:sampling}), and single requests stop at EOS or $512$ tokens, excluding prefill and setup.
5-Bench spans $32\text{K}$, $64\text{K}$, and $128\text{K}$ length buckets from RULER \citep{hsieh2024ruler}, MRCR \citep{openai2025mrcr}, AgentLongBench (ALB; \citealp{agentlongbench2026}), and MemoryAgentBench (MemA; \citealp{memoryagentbench2025}), together with native-length BFCL-v3 (BFCL) histories \citep{patil2025bfclv3}. 3-Long ($16$--$128\text{K}$) combines LongBench v2 (LB-v2; \citealp{longbench}), RepoBench-P (Repo; \citealp{repobench}), and GovReport (GovRep; \citealp{govreport}). LongCat-Flash-Lite serving uses PublicLong-64 ($64\text{K}$--$128\text{K}$ prompts from 5-Bench and 3-Long, balanced across $8$ ranks up to $B=96$) and its 5-Bench-64 subset ($B=48$).

\subsection{MLA Results on LongCat-Flash-Lite}
On LongCat-Flash-Lite under DP8 attention and EP8 (Table~\ref{tab:longcat3b}), \method{} achieves the highest 5-Bench acceptance among all evaluated methods, with the largest gain over HiDraft on $128\text{K}$ multi-round retrieval, while reducing per-request private draft KV by $99.9\%$. Under matched concurrency on 5-Bench-64 ($B=48$), \method{} reaches $2.03\times$ Target AR throughput, surpassing both GPU-resident ($7.3\%$) and host-offloaded ($18.5\%$) HiDraft (DFlash).

In concurrent long-context serving at higher load, private draft KV directly constrains target KV capacity. At pool fraction $0.50$, \method{} preserves $51.8\%$ more target KV slots per rank than GPU HiDraft, enabling $B=96$ concurrent requests on PublicLong-64 without retractions whereas GPU HiDraft is memory-limited to $B=72$, yielding $13.5\%$ higher cluster decode throughput ($1.64\times$ Target AR). Offloading HiDraft to host DRAM restores $B=96$ while requiring $177.4$\,GiB of pinned host memory across the cluster, yet host-to-device transfer overhead leaves \method{} $13.2\%$ faster at identical concurrency.

These gains persist across pool fractions ($0.55$ and $0.70$) and matched-batch controls (see Appendix~\ref{app:longcat}): \method{} achieves $14.4\%$ higher peak throughput than GPU HiDraft at $0.55$, leads at matched batches under $0.50$ and $0.70$ (matching at $0.55$ for $s=1$, $+4.6\%$ for $s=4$) and across all fractions on 5-Bench-64 ($2.7\%$--$7.3\%$ at $s=1$), and surpasses host HiDraft in every regime.

\subsection{GQA Results on Qwen3-4B and 8B}
\begin{table}[t]
\centering \setlength{\belowcaptionskip}{4pt} \caption{Mean acceptance length ($\tau$) on Qwen3 ($s=1$) across all five 5-Bench tasks and all three 3-Long tasks. Within each target, bold marks the highest bounded-KV value; linear-KV methods below the rule are shown for reference. $^\ast$ denotes \anchor{}. HiDraft (DSpark) applies training-free layer-$17$ retrieval on each target's frozen DSpark checkpoint. Draft KV counts logical private history per $128\text{K}$ request (blue for linear growth). \hyperref[tab:sampling]{Appendix~\ref*{app:sampling}} reports sampling results.}
\label{tab:qwen8b} \footnotesize 
\renewcommand{\arraystretch}{0.98}
\setlength{\tabcolsep}{2.0pt}
\begin{tabular*}{\textwidth}{@{\extracolsep{\fill}}llccccccccccc@{}}
\toprule
\multirow{2}{*}[-2pt]{\textbf{Method}} & \multirow{2}{*}[-2pt]{\textbf{Attn.}} & \multicolumn{6}{c}{\textbf{5-Bench}} & \multicolumn{4}{c}{\textbf{3-Long}} & \multirow{2}{*}[-2pt]{\textbf{Draft KV}} \\
\cmidrule(lr){3-8}\cmidrule(lr){9-12}
 & & \textbf{RULER} & \textbf{MRCR} & \textbf{ALB} & \textbf{MemA} & \textbf{BFCL} & \textbf{Avg} & \textbf{LB-v2} & \textbf{Repo} & \textbf{GovRep} & \textbf{Avg} & \\
\midrule
\rowcolor{bandgray}\multicolumn{13}{@{}l}{\textit{Qwen3-4B}} \\
DSpark & GQA(SWA) & 2.93 & 2.03 & 2.83 & 2.24 & 2.09 & 2.28 & 2.27 & \textbf{3.02} & 2.07 & 2.36 & $20.31$\,MiB \\
DFly2 & GQA(Sh.) & 2.87 & 2.25 & 3.20 & 2.18 & 2.06 & 2.44 & 2.26 & 2.60 & 2.12 & 2.30 & --- \\
\textbf{\method{}$^{\ast}$} & GQA(Anc.) & \textbf{3.30} & \textbf{2.37} & \textbf{3.44} & \textbf{2.26} & \textbf{2.17} & \textbf{2.61} & \textbf{2.41} & 3.01 & \textbf{2.24} & \textbf{2.49} & $10.31$\,MiB \\
\cmidrule{1-13}
DFlash & GQA(Full) & 2.90 & 2.29 & 3.16 & 2.16 & 2.20 & 2.47 & 2.25 & 3.06 & 2.10 & 2.38 & \textcolor{kvblue}{$2.50$\,GiB} \\
HiDraft (DSpark) & GQA(Retr.) & 3.36 & 2.29 & 3.48 & 2.27 & 2.19 & 2.56 & 2.44 & 3.15 & 2.24 & 2.53 & \textcolor{kvblue}{$2.50$\,GiB} \\
\midrule
\rowcolor{bandgray}\multicolumn{13}{@{}l}{\textit{Qwen3-8B}} \\
DSpark & GQA(SWA) & 3.19 & 2.06 & 2.81 & 2.33 & 1.92 & 2.32 & 2.24 & 2.68 & 2.03 & 2.27 & $20.31$\,MiB \\
DFly2 & GQA(Sh.) & 3.19 & 2.28 & 2.86 & 2.17 & 1.91 & 2.46 & 2.18 & 2.35 & 2.00 & 2.16 & --- \\
\textbf{\method{}$^{\ast}$} & GQA(Anc.) & \textbf{3.62} & \textbf{2.39} & \textbf{3.22} & \textbf{2.36} & \textbf{2.11} & \textbf{2.65} & \textbf{2.41} & \textbf{2.83} & \textbf{2.16} & \textbf{2.42} & $10.31$\,MiB \\
\cmidrule{1-13}
DFlash & GQA(Full) & 3.03 & 2.15 & 2.87 & 2.21 & 2.03 & 2.37 & 2.19 & 2.70 & 1.99 & 2.24 & \textcolor{kvblue}{$2.50$\,GiB} \\
HiDraft (DSpark) & GQA(Retr.) & 3.57 & 2.33 & 3.12 & 2.37 & 2.02 & 2.59 & 2.39 & 2.76 & 2.15 & 2.39 & \textcolor{kvblue}{$2.50$\,GiB} \\
\bottomrule
\end{tabular*} \vspace{-8pt} \end{table} \par \enlargethispage{1\baselineskip} On both Qwen3-4B and Qwen3-8B (Table~\ref{tab:qwen8b}), \anchor{} achieves the highest acceptance among bounded-KV drafters across all five 5-Bench tasks, LongBench v2, GovReport, and both suite averages (and on RepoBench-P at 8B, matching DSpark within $0.01$ at 4B) while reducing private draft KV by $99.6\%$ relative to full-history baselines. On Qwen3-4B, \anchor{} surpasses full-history HiDraft (DSpark) on MRCR and 5-Bench across all tested temperatures ($T\in\{0,0.6,1.0\}$) and on 3-Long at $T=0.6$. On Qwen3-8B, \anchor{} surpasses all baselines, including full-history DFlash and HiDraft (DSpark), on RULER, MRCR, AgentLongBench, BFCL-v3, LongBench v2, RepoBench-P, GovReport, and both aggregate suites (5-Bench and 3-Long), as well as under stochastic sampling at $T=0.6$ and $T=1.0$ (see \hyperref[tab:sampling]{Appendix~\ref*{app:sampling}}).

\subsection{Ablation Study}
\label{sec:ablation}

\textbf{MLA ablations on LongCat-Flash-Lite.}
Holding the trained LongCat-Flash-Lite \method{} checkpoint and $528+496$ slot budget fixed (Table~\ref{tab:mla_ablation}), we evaluate two inference-time ablations: \textit{w/o Re-RoPE} strips positional re-encoding from far target keys while retaining local rotations, and \textit{w/ Raw1K} replaces layer-$14$ attention-mass page selection with the target's native sparse-attention indexer logits.
Replacing attention-mass selection with raw indexer logits reduces 5-Bench decode throughput by $6.0\%$, whereas removing compact Re-RoPE causes substantial degradation across both 5-Bench and 3-Long. Because MLA far states are read in place from the target cache, expanding the far-page budget at inference further improves 3-Long acceptance with zero additional private draft KV (see \hyperref[tab:mla_elastic]{Appendix~\ref*{app:longcat}}).

\begin{wraptable}[10]{r}{0.47\textwidth}
\vspace{-12pt}
\setlength{\abovecaptionskip}{0pt}
\setlength{\belowcaptionskip}{0pt}
\centering
\caption{MLA ablation results on LongCat-Flash-Lite (TP8, $s=1$, $1.74$\,MiB/GPU KV). \hyperref[tab:s4_appendix]{Appendix~\ref*{app:longcat}} reports the DP8 $s=4$ control.}
\label{tab:mla_ablation}

\vspace{6pt}
\footnotesize
\renewcommand{\arraystretch}{1.06}
\setlength{\tabcolsep}{4pt}
\begin{tabular*}{\linewidth}{@{\extracolsep{\fill}}lccc@{}}
\toprule
\textbf{MLA Variant} & \textbf{5-Bench} & \textbf{3-Long} & \textbf{5-B tok/s} \\
\midrule
\textbf{\method{}} & \textbf{5.69} & \textbf{2.77} & \textbf{556.61} \\
\quad w/o Re-RoPE & 3.47 & 2.51 & 335.68 \\
\quad w/ Raw1K & 5.53 & \textbf{2.77} & 522.94 \\
\bottomrule
\end{tabular*}
\vspace{-8pt}
\end{wraptable}

\textbf{GQA ablations on Qwen3.}
Table~\ref{tab:causal} separates two groups of ablations under the same $10.31$\,MiB private budget ($528$ near and $496$ far slots).
First, we isolate each component on the fixed Table~\ref{tab:qwen8b} \anchor{} checkpoints without retraining: \textit{w/ Random Far} replaces layer-$17$ top-$N_{\text{far}}$ selection with uniform random distant slots; \textit{w/o Near Residual} zeros the private near residual ($\alpha_K^{(\ell)}=\alpha_V^{(\ell)}=0$) so near slots rely solely on the shared target basis; and \textit{w/o Markov Head} disables the rank-$256$ Markov refinement head at readout (leaving attention unchanged). All three perturbations degrade acceptance across every 5-Bench and 3-Long task on both 4B and 8B (Figure~\ref{fig:lockin}c; see \hyperref[tab:ablation_deltas]{Appendix~\ref*{app:sampling}}).
Second, we retrain the two unanchored fusion baselines from Section~\ref{sec:method} from random initialization under the matched training schedule, data mixture, selector, and Markov head: \textit{Naive SepGate} (separate near/far softmaxes with a learned $\tanh$ gate) and \textit{Naive JointLSE} (single joint-softmax log-sum-exp over unanchored private near KV and projected far target KV). Naive JointLSE fails to improve over a sliding window on either target, while Naive SepGate yields smaller gains and remains well below \anchor{} across 5-Bench and 3-Long on both model scales.

\begin{table}[h!] \vspace{-4pt} \setlength{\abovecaptionskip}{3pt} \setlength{\belowcaptionskip}{4pt}
\centering
\caption{GQA ablation results on Qwen3-4B and Qwen3-8B ($s=1$, $10.31$\,MiB per request) across all five 5-Bench tasks and all three 3-Long tasks. All retrained variants share the Table~\ref{tab:qwen8b} training schedule; the first four rows per target evaluate the fixed Table~\ref{tab:qwen8b} checkpoint. Final Far reports first-block attention mass on distant keys in the final draft layer (layer $4$) on 5-Bench. $^a$Readout leaves attention unchanged. $^b$Separate softmaxes.}
\label{tab:causal}
\footnotesize

\renewcommand{\arraystretch}{0.98}
\setlength{\tabcolsep}{2.4pt}
\begin{tabular*}{\textwidth}{@{\extracolsep{\fill}}lccccccccccc@{}}
\toprule
\multirow{2}{*}[-2pt]{\textbf{GQA Ablation Variant}} & \multicolumn{6}{c}{\textbf{5-Bench}} & \multicolumn{4}{c}{\textbf{3-Long}} & \multirow{2}{*}[-2pt]{\textbf{Final Far (\%)}} \\
\cmidrule(lr){2-7}\cmidrule(lr){8-11}
 & \textbf{RULER} & \textbf{MRCR} & \textbf{ALB} & \textbf{MemA} & \textbf{BFCL} & \textbf{Avg} & \textbf{LB-v2} & \textbf{Repo} & \textbf{GovRep} & \textbf{Avg} & \\
\midrule
\rowcolor{bandgray}\multicolumn{12}{@{}l}{\textit{Qwen3-4B}} \\
\textbf{\method{}$^{\ast}$} & \textbf{3.30} & \textbf{2.37} & \textbf{3.44} & \textbf{2.26} & \textbf{2.17} & \textbf{2.61} & \textbf{2.41} & 3.01 & \textbf{2.24} & \textbf{2.49} & 24.03 \\
\quad w/ Random Far & 2.84 & 1.74 & 2.55 & 2.24 & 2.00 & 2.03 & 2.20 & 2.81 & 2.00 & 2.27 & --- \\
\quad w/o Near Residual & 2.47 & 2.04 & 2.63 & 1.97 & 1.81 & 2.17 & 2.00 & 2.22 & 1.90 & 2.02 & --- \\
\quad w/o Markov Head & 2.42 & 1.97 & 2.54 & 1.69 & 2.01 & 2.07 & 1.92 & 2.57 & 1.84 & 2.04 & 24.03\textsuperscript{$a$} \\
\cmidrule(lr){1-12}
\quad \textit{Retrained:} Naive SepGate & 3.20 & 2.14 & 3.15 & 2.25 & 2.11 & 2.41 & 2.34 & \textbf{3.02} & 2.15 & 2.43 & ---\textsuperscript{$b$} \\
\quad \textit{Retrained:} Naive JointLSE & 2.88 & 1.95 & 2.70 & \textbf{2.26} & 2.02 & 2.20 & 2.25 & 2.92 & 2.05 & 2.33 & 1.23 \\
\midrule
\rowcolor{bandgray}\multicolumn{12}{@{}l}{\textit{Qwen3-8B}} \\
\textbf{\method{}$^{\ast}$} & \textbf{3.62} & \textbf{2.39} & \textbf{3.22} & \textbf{2.36} & \textbf{2.11} & \textbf{2.65} & \textbf{2.41} & \textbf{2.83} & \textbf{2.16} & \textbf{2.42} & 29.08 \\
\quad w/ Random Far & 3.18 & 1.85 & 2.85 & 2.32 & 2.02 & 2.17 & 2.22 & 2.66 & 2.00 & 2.24 & --- \\
\quad w/o Near Residual & 2.50 & 1.91 & 2.36 & 1.92 & 1.71 & 2.05 & 1.90 & 1.98 & 1.77 & 1.87 & --- \\
\quad w/o Markov Head & 2.53 & 2.03 & 2.55 & 1.83 & 1.91 & 2.15 & 1.92 & 2.48 & 1.77 & 1.99 & 29.08\textsuperscript{$a$} \\
\cmidrule(lr){1-12}
\quad \textit{Retrained:} Naive SepGate & 3.26 & 2.11 & 2.93 & 2.35 & 1.96 & 2.38 & 2.27 & 2.67 & 2.04 & 2.28 & ---\textsuperscript{$b$} \\
\quad \textit{Retrained:} Naive JointLSE & 3.27 & 2.05 & 2.84 & 2.30 & 1.90 & 2.32 & 2.26 & 2.65 & 2.02 & 2.27 & 4.19 \\
\bottomrule
\end{tabular*}
\vspace{-6pt} \end{table}

%% file: sections/04_analysis.tex
\section{Analysis and Systems Efficiency}
\label{sec:analysis}
\subsection{Layerwise Far Attention Mass}

\begin{figure}[t]
\centering
\includegraphics[width=\textwidth]{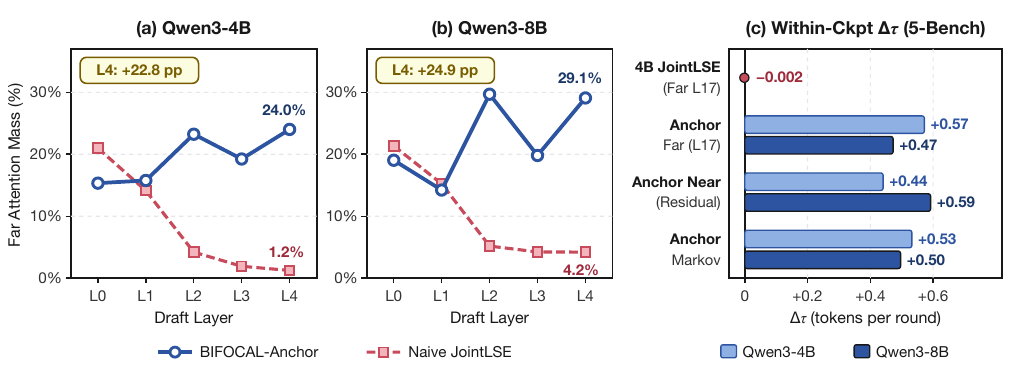}
\caption{Far attention and acceptance on 5-Bench. (a, b) Mean mass on distant keys in the first block across draft layers. Labels give the final-layer (layer $4$) difference from JointLSE in percentage points. (c) Within-checkpoint changes in $\tau$. All points and bars report default minus ablation (computed from unrounded values).}
\label{fig:lockin}
\end{figure}

JointLSE assigns minimal attention mass to distant keys in the final draft layer, falling to $1.23\%$ on 4B (remaining below $1.3\%$ across all three epochs) and $4.19\%$ on 8B (Figure~\ref{fig:lockin}). Replacing target-layer selection with random selection changes JointLSE's acceptance negligibly (see \hyperref[tab:ablation_deltas]{Appendix~\ref*{app:sampling}}).

In contrast, \anchor{} maintains substantial final-layer far attention mass throughout training, remaining above $22\%$ on 4B and $27\%$ on 8B across all three epochs. Zeroing the local residual at inference sharply degrades acceptance across both long suites (Table~\ref{tab:causal}), confirming that shared-basis alignment and private local residuals are jointly necessary.

\begin{figure}[t]
\centering
\includegraphics[width=\textwidth]{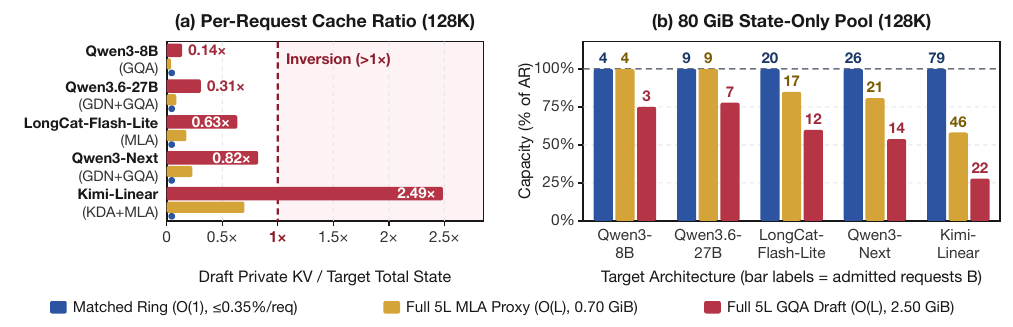}
\caption{Draft state relative to target state at $128\text{K}$ and admission in an $80$\,GiB state pool (BF16 KV, weights excluded). (a) A full GQA draft reaches $2.49\times$ the target state on Kimi-Linear \citep{kimiteam2025kimilinear}. (b) The indicated rings retain all AR slots for the five targets. Full GQA leaves only $22$ of $79$ on Kimi-Linear.}
\label{fig:kv_inversion}
\end{figure}

\begin{table}[htbp]
\centering
\caption{Concurrent Qwen3-8B GPU decoding at $128\text{K}$ ($s=1$, $130{,}560$-token prompts, up to $128$ output tokens) and draft KV initialization latency after target prefill at $128\text{K}$. Each budget reports the largest admitted batch $B_{\max}$ per GPU and aggregate decode throughput with speedup over Target AR. HiDraft (DSpark, GPU) hits KV pool limits at $B=5$ ($141$\,GiB; $B=6$ requires $\ge 123.02$\,GiB) and $B=2$ ($80$\,GiB; $B=3$ requires $\ge 61.51$\,GiB), whereas \anchor{} preserves full AR concurrency and achieves higher throughput under both budgets. Bold marks the best speculative method per column. Draft KV is logical private storage per $128\text{K}$ request.}
\label{tab:concurrent}
\small
\renewcommand{\arraystretch}{1.06}
\setlength{\tabcolsep}{4.0pt}
\begin{tabular*}{\textwidth}{@{\extracolsep{\fill}}llcccccc@{}}
\toprule
\multirow{2}{*}[-2pt]{\textbf{Method}} & \multirow{2}{*}[-2pt]{\textbf{Attn.}} & \multicolumn{2}{c}{\textbf{141\,GiB (112\,GiB KV)}} & \multicolumn{2}{c}{\textbf{80\,GiB (56\,GiB KV)}} & \multirow{2}{*}[-2pt]{\textbf{KV Init (ms)}} & \multirow{2}{*}[-2pt]{\textbf{Draft KV}} \\
\cmidrule(lr){3-4}\cmidrule(lr){5-6}
 & & \textbf{$B_{\max}$} & \textbf{tok/s ($\times$AR)} & \textbf{$B_{\max}$} & \textbf{tok/s ($\times$AR)} & & \\
\midrule
Target AR & --- & 6 & 27.85 (1.00$\times$) & 3 & 26.35 (1.00$\times$) & --- & --- \\
 \textbf{\method{}$^{\ast}$} & GQA(Anc.) & \textbf{6} & \textbf{52.84 (1.90$\times$)} & \textbf{3} & \textbf{51.94 (1.97$\times$)} & \textbf{2.38} & $10.31$\,MiB \\
HiDraft (DSpark, GPU) & GQA(Retr.) & 5 & 51.15 (1.84$\times$) & 2 & 49.80 (1.89$\times$) & 75.17 & \textcolor{kvblue}{$2.50$\,GiB} \\
\bottomrule
\end{tabular*}
\end{table}

\subsection{Draft KV Scaling and Concurrency}
\paragraph{Draft KV initialization after prefill.}
Before the first speculative decoding step can run after target prefill, a drafter must populate its private KV cache from the prefilled prompt's target hidden states.
Full-history drafters (DFlash and HiDraft) must project and write all $L$ prompt tokens into their private cache, so initialization latency scales linearly with prompt length---requiring $75.17$\,ms for HiDraft and $85.17$\,ms for DFlash to materialize $2.50$\,GiB of draft KV at $128\text{K}$ on Qwen3-8B (Table~\ref{tab:concurrent}).
In contrast, \anchor{} projects and writes only its $528$ near-ring slots ($16$ sinks and the $512$ most recent prompt tokens, $10.31$\,MiB) while leaving distant tokens in the already-populated target KV cache, keeping initialization nearly constant at $2.38$\,ms ($31.6$--$35.8\times$ faster).

\paragraph{Concurrent decoding.}
Across eight loaded GPUs, we evaluate $130{,}560$-token prompts up to $128$ output tokens (Table~\ref{tab:concurrent}). Under both $141$\,GiB ($112$\,GiB KV pool) and $80$\,GiB ($56$\,GiB KV pool) memory budgets, \anchor{} preserves full AR concurrency ($B=6$ and $B=3$ requests per GPU), whereas GPU HiDraft (DSpark) is memory-limited to $B=5$ and $B=2$, respectively. At maximum admitted concurrency, \anchor{} achieves higher aggregate throughput than GPU HiDraft under both budgets while reducing private draft KV by $99.6\%$.

\paragraph{Scaling to compressed and hybrid targets.}
This memory bottleneck intensifies as target models compress their own KV state through MLA or hybrid linear-attention layers (Figure~\ref{fig:kv_inversion}).
Across five representative target architectures at $128\text{K}$, a full-history GQA draft cache grows from a modest fraction on Qwen3-8B to $0.63\times$ the target state on LongCat-Flash-Lite and $2.49\times$ on Kimi-Linear \citep{kimiteam2025kimilinear}, substantially reducing concurrent capacity in an $80$\,GiB state pool (Figure~\ref{fig:kv_inversion}b).
On a hybrid Qwen3.6-27B target, bounding draft KV to an $O(1)$ ring preserves full AR request admission at both $128\text{K}$ and $256\text{K}$, whereas full GQA draft history cuts admission by $30$--$40\%$.
Across all five architectures, bounded rings keep private draft memory negligible and retain full AR concurrency.

\subsection{Memory and Fused Throughput}
Our fused Triton kernel transforms far keys in registers and projects values after attention, executing the far branch and merge $13.3\times$ faster than fetching HiDraft's KV from pinned host DRAM on 5-Bench (see \hyperref[tab:breakdown]{Appendix~\ref*{app:timing}}).

In single-request Qwen3-8B decoding on the same serving stack, target verifier, and five-layer CUDA-graph harness ($s=1$, comparing native baseline implementations against \anchor{} with its fused kernels and rank-$256$ Markov head), \anchor{} outperforms DSpark by $13.2\%$ on 5-Bench and $6.1\%$ on 3-Long, outperforms host-offloaded HiDraft (DSpark) by $12.8\%$ on 5-Bench and $11.8\%$ on 3-Long, and surpasses GPU-resident HiDraft by $2.6\%$ on 5-Bench and $1.7\%$ on 3-Long while reducing private KV by $99.6\%$ (see Appendix~\ref{app:timing}).

\paragraph{Amortized page-selection caching.}
Caching selected far indices across $s=4$ verification rounds reduces Qwen3-8B layer-$17$ selector latency nearly fourfold ($0.19$\,ms to $0.05$\,ms per round; see \hyperref[tab:breakdown]{Appendix~\ref*{app:timing}}).
On LongCat-Flash-Lite (DP8 attention and EP8), $s=4$ retains $98.0\%$ of $s=1$ 5-Bench acceptance (remaining above full-history HiDraft) and reaches $2.04\times$ Target AR on 5-Bench-64 ($B=48$). With the incremental retrieval-signal ring enabled, $s=1$ already reaches $2.03\times$ Target AR on 5-Bench-64 and matches or exceeds $s=4$ on PublicLong-64 ($B=96$) across pool fractions $0.50$--$0.70$, bringing per-round selection cost close to $s=4$ without staleness (see \hyperref[tab:s4_appendix]{Appendix~\ref*{app:longcat}}).

%% file: sections/05_conclusion.tex
\section{Conclusion}
\label{sec:conclusion}

Long-context speculative decoding faces a fundamental tension between keeping private draft KV bounded and retaining distant context for high acceptance.
We introduced \method{}, which decouples near-field and far-field drafting inside one compact Re-RoPE softmax by pairing an $O(1)$ private near ring with zero-copy reads of target-selected distant KV, supported by lightweight signal and index caching across rounds.
On MLA targets, near and far latents share a single compressed cache directly; on GQA targets, where unaligned private and target KV starve distant attention in the final draft layer, \anchor{} aligns both subspaces through zero-initialized local residuals on an adapted target basis and fuses far key transformation with online log-sum-exp merging in Triton.
Across LongCat-Flash-Lite and Qwen3-4B/8B, \method{} reduces $128\text{K}$ private draft KV by $99.6\%$--$99.9\%$ without host offload, delivers strong long-context acceptance across eight benchmarks, and improves concurrent serving efficiency while preserving full autoregressive concurrency.
At $128\text{K}$, bounding private state also cuts draft KV initialization time after prefill by more than $30\times$ compared with linear-history drafters.
As target models increasingly rely on MLA and hybrid linear-attention architectures with small per-request states, decoupling bounded private drafting from zero-copy target KV reuse offers a scalable foundation for long-context speculative decoding.

%% file: sections/06_appendix_bifocal.tex
\section{Architecture Summary and Implementation Details}
\label{app:impl}

\begin{table}[htbp]
\centering
\caption{BF16 draft KV at $128\text{K}$ ($131{,}072$ tokens), per request (Qwen3 and LongCat-Flash-Lite DP8 $\text{attn\_tp}=1$) and per GPU at TP8 ($^\dagger$projected; $^\ddagger$LongCat-Flash-Lite DFlash uses $20.31$\,MiB per request under DP8 and $2.54$\,MiB/GPU under TP8). Five GQA layers use $20$\,KiB per slot ($2.50$\,GiB for full history; $10.3125$\,MiB for $528$ slots). Three MLA layers use $3\times576\times2$ bytes per slot ($1.7402$\,MiB per request on one DP8 rank or per GPU when replicated across TP8). Both rings offload $0$\,B of draft KV.}
\label{tab:decisions}
\scriptsize
\renewcommand{\arraystretch}{1.10}
\setlength{\tabcolsep}{2.6pt}
\begin{tabular*}{\textwidth}{@{\extracolsep{\fill}}llccccc@{}}
\toprule
\textbf{Method} & \textbf{Attn.} & \textbf{GPU KV (Req / TP8)} & \textbf{Host KV} & \textbf{Priv. Far} & \textbf{Target Reads} & \textbf{Signal / Cadence} \\
\midrule
DFlash (Qwen / LC) & GQA(Full/SWA) & $2.50$\,GiB / $20.31$\,MiB$^{\ddagger}$ & --- & Full / --- & --- & None \\
DSpark & GQA(SWA) & $20.31$\,MiB / $2.54$\,MiB$^{\dagger}$ & --- & --- & --- & None \\
DFly2 & MLA/GQA(Sh.) & --- / --- & --- & --- & Shared & Passive / Layer 17 \\
HiDraft (GPU) & GQA(Retr.) & $2.50$\,GiB / $320.00$\,MiB & --- & $O(L)$ & --- & Layer 14/17 ($s=1$) \\
HiDraft (Host) & GQA(Retr.) & $20.00$\,MiB / $2.50$\,MiB$^{\dagger}$ & $2.50$\,GiB & Host & --- & Layer 14/17 ($s=1$) \\
\method{} (MLA) & MLA(Hybrid) & $1.74$\,MiB / $1.74$\,MiB & --- & --- & $\le 496$ far & Layer 14 ($s=1,4$) \\
\method{}$^{\ast}$ (GQA) & GQA(Anchor) & $10.31$\,MiB / $1.29$\,MiB$^{\dagger}$ & --- & --- & $528$ near, $\le 496$ far & Layer 17 ($s=1,4$) \\
\bottomrule
\end{tabular*}
\end{table}

\paragraph{Kernel validation on Qwen3.}
We invert both YaRN rotation and amplitude scaling before applying $W_K$ in registers. Applying $W_V$ after attention reduces projected rows per KV head from $496$ to $16(32/8)=64$ ($7.75\times$ at full occupancy; $2\times$ at $128$ slots).
At lengths $512$, $529$, $764$, $4{,}096$, and $131{,}072$ with and without the near residual, maximum absolute errors against an FP32 reference were $5.96\times10^{-7}$ in FP32 and $1.39\times10^{-3}$ in BF16 before final cast; the value-projection identity error was at most $4.47\times10^{-7}$. Both fused variants matched unfused outputs across all evaluated prompts.

\paragraph{Training protocol.}
All Table~\ref{tab:qwen8b} and Table~\ref{tab:causal} runs on Qwen3-4B and 8B train from random initialization under a matched schedule on the PerfectBlend \citep{xu2024perfectblend} and LongAlign-10k \citep{bai2024longalign} ($8\text{K}$--$64\text{K}$ tokens) mixture. Four anchors per sequence supervise $15$ predictions each. The 8B loss is CE $+0.5$ TV $+0.5$ KL weighted by $\exp(-j/5)$; 4B uses $0.25$ CE $+0.75$ KL (with $\exp(-j/6)$ for baselines and JointLSE).
AdamW uses $\beta=(0.9,0.95)$, weight decay $0.01$, gradient clip $1$, $3$--$5\%$ warmup to $2\times10^{-4}$, and cosine decay to $2\times10^{-5}$. On Qwen3, host HiDraft stages $1{,}024$ slots on GPU with synchronous pinned-memory copies.

\paragraph{5-Bench inputs.}
Each length bucket ($32\text{K}$, $64\text{K}$, and $128\text{K}$) combines prompts from RULER, MRCR, AgentLongBench, and MemoryAgentBench, while BFCL-v3 evaluates multi-turn categories at their native lengths ($3{,}824$--$7{,}990$ Qwen3 tokens; $3{,}842$--$8{,}094$ LongCat-Flash-Lite tokens) on fixed tool-call histories without tool execution.

\FloatBarrier

\section{Stochastic Sampling and Paired Ablation Results}
\label{app:sampling}

\begin{table}[htbp]
\centering
\caption{Mean acceptance length ($\tau$) across temperatures ($s=1$). On 4B 3-Long at $T=0,0.6,1.0$, \anchor{} scores $2.49$, $2.40$, and $2.12$; HiDraft (DSpark) $2.53$, $2.39$, and $2.13$; DSpark $2.36$, $2.28$, and $2.03$; DFly2 $2.30$, $2.21$, and $2.00$; and DFlash $2.38$, $2.24$, and $2.00$.}
\label{tab:sampling}
\small
\renewcommand{\arraystretch}{1.05}
\setlength{\tabcolsep}{4.8pt}
\begin{tabular*}{\textwidth}{@{\extracolsep{\fill}}lccccccccc@{}}
\toprule
\multirow{2}{*}[-2pt]{\textbf{Method}} & \multicolumn{3}{c}{\textbf{Qwen3-4B $\cdot$ 5-Bench}} & \multicolumn{3}{c}{\textbf{Qwen3-8B $\cdot$ 5-Bench}} & \multicolumn{3}{c}{\textbf{Qwen3-8B $\cdot$ 3-Long}} \\
\cmidrule(lr){2-4}\cmidrule(lr){5-7}\cmidrule(lr){8-10}
& $T{=}0$ & $T{=}0.6$ & $T{=}1.0$ & $T{=}0$ & $T{=}0.6$ & $T{=}1.0$ & $T{=}0$ & $T{=}0.6$ & $T{=}1.0$ \\
\midrule
DSpark & 2.28 & 2.23 & 2.05 & 2.32 & 2.28 & 2.14 & 2.27 & 2.21 & 2.01 \\
DFly2 & 2.44 & 2.34 & 2.21 & 2.46 & 2.45 & 2.21 & 2.16 & 2.09 & 1.92 \\
HiDraft (DSpark) & 2.56 & 2.50 & 2.29 & 2.59 & 2.55 & 2.31 & 2.39 & 2.30 & 2.08 \\
Naive SepGate & 2.41 & 2.39 & 2.14 & 2.38 & 2.35 & 2.17 & 2.28 & 2.23 & 2.01 \\
Naive JointLSE & 2.20 & 2.20 & 2.00 & 2.32 & 2.29 & 2.14 & 2.27 & 2.20 & 1.99 \\
\textbf{\method{}$^{\ast}$} & \textbf{2.61} & \textbf{2.58} & \textbf{2.33} & \textbf{2.65} & \textbf{2.65} & \textbf{2.53} & \textbf{2.42} & \textbf{2.33} & \textbf{2.13} \\
\bottomrule
\end{tabular*}
\end{table}

\begin{table}[htbp]
\centering
\caption{Within-checkpoint paired differences (default minus ablation on identical prompts, computed from unrounded values). \anchor{} uses the Table~\ref{tab:qwen8b} checkpoints; JointLSE uses the retrained Table~\ref{tab:causal} checkpoints.}
\label{tab:ablation_deltas}
\small
\renewcommand{\arraystretch}{1.06}
\setlength{\tabcolsep}{12pt}
\begin{tabular}{@{}lcc@{}}
\toprule
\textbf{Ablation on 5-Bench ($T=0$)} & \textbf{Qwen3-4B $\Delta\tau$} & \textbf{Qwen3-8B $\Delta\tau$} \\
\midrule
\anchor{} with random far selection & $+0.57$ & $+0.47$ \\
\anchor{} without the near residual & $+0.44$ & $+0.59$ \\
\anchor{} without the Markov head & $+0.53$ & $+0.50$ \\
\cmidrule(lr){1-3}
JointLSE with random far selection & $-0.002$ & $-0.001$ \\
\bottomrule
\end{tabular}
\end{table}

\begin{table}[htbp]
\centering
\caption{Paired $\Delta\tau$ of training-free HiDraft (DSpark) relative to its frozen DSpark base checkpoint across temperatures (zero additional training).}
\label{tab:hidraft_deltas}
\small
\renewcommand{\arraystretch}{1.06}
\setlength{\tabcolsep}{7pt}
\begin{tabular*}{\textwidth}{@{\extracolsep{\fill}}lcccccc@{}}
\toprule
\multirow{2}{*}[-2pt]{\textbf{Suite}} & \multicolumn{3}{c}{\textbf{Qwen3-4B: HiDraft (DSpark) $-$ DSpark}} & \multicolumn{3}{c}{\textbf{Qwen3-8B: HiDraft (DSpark) $-$ DSpark}} \\
\cmidrule(lr){2-4}\cmidrule(lr){5-7}
& $T=0$ & $T=0.6$ & $T=1.0$ & $T=0$ & $T=0.6$ & $T=1.0$ \\
\midrule
5-Bench & $+0.286$ & $+0.274$ & $+0.245$ & $+0.267$ & $+0.262$ & $+0.170$ \\
3-Long & $+0.166$ & $+0.111$ & $+0.097$ & $+0.122$ & $+0.089$ & $+0.073$ \\
\bottomrule
\end{tabular*}
\end{table}

\FloatBarrier

\section{Latency Breakdown and Single-Request Timing}
\label{app:timing}

\begin{table}[htbp]
\centering
\caption{CUDA-event latency breakdown (ms/round) on Qwen3-8B 5-Bench ($B=1$, $T=0$) on a single GPU worker under the same target verifier, rank-$256$ Markov head, and five-layer CUDA-graph harness (native baseline implementations vs.\ \anchor{} with its fused Triton kernels), recorded separately from uninstrumented throughput. Backbone times differ by at most $0.010$\,ms. $^{\dagger}$Host fetch from pinned CPU memory ($13.3\times$ slower than \anchor{}'s far branch and merge). On the same worker, $s=4$ reduced \anchor{} selector time to $0.05$\,ms ($18.11$\,ms instrumented total); in an earlier paired timing pass, DFly2 spent $1.08$\,ms reading all $1{,}024$ shared slots ($18.96$\,ms total). Totals use unrounded stage times.}
\label{tab:breakdown}
\footnotesize
\renewcommand{\arraystretch}{1.06}
\setlength{\tabcolsep}{4.0pt}
\begin{tabular*}{\textwidth}{@{\extracolsep{\fill}}lccccccccc@{}}
\toprule
\textbf{Qwen3-8B 5-Bench Method} & \textbf{Selector} & \textbf{Append} & \textbf{Near} & \textbf{Far} & \textbf{Backbone} & \textbf{Markov} & \textbf{Verify} & \textbf{Other} & \textbf{Total (ms)} \\
\midrule
Target AR & --- & --- & --- & --- & --- & --- & 14.87 & 0.06 & 14.93 \\
DSpark & --- & 0.22 & 0.33 & --- & 1.54 & 0.49 & 15.41 & 0.12 & \underline{18.11} \\
HiDraft (DSpark, GPU) & 0.19 & 0.22 & 0.33 & --- & 1.54 & 0.50 & 15.43 & 0.10 & 18.31 \\
HiDraft (DSpark, Host) & 0.20 & 0.29 & 0.33 & 1.73$^{\dagger}$ & 1.54 & 0.50 & 15.43 & 0.12 & 20.13 \\
\textbf{\method{}$^{\ast}$ ($s=1$)} & 0.19 & 0.10 & 0.08 & 0.13 & 1.55 & 0.49 & 15.57 & 0.12 & 18.24 \\
\bottomrule
\end{tabular*}
\end{table}

\paragraph{Timing.}
The single-worker Qwen3-8B timing run covers all evaluated turns across 5-Bench and 3-Long under the same target verifier and five-layer CUDA-graph harness, comparing native baseline implementations against \anchor{} with its fused kernels. On 5-Bench, \anchor{} ($s=1$, $145.71$ tok/s) achieves $1.1317\times$ DSpark, $1.1277\times$ Host HiDraft (DSpark), and $1.0261\times$ GPU HiDraft decode speed; on 3-Long ($140.54$ tok/s), it achieves $1.0609\times$ DSpark, $1.1183\times$ Host HiDraft, and $1.0175\times$ GPU HiDraft. Raising $s$ from $1$ to $4$ reduces uninstrumented \anchor{} round time from $18.17$ to $18.05$\,ms on 5-Bench ($141.38$ tok/s) and from $17.20$ to $17.08$\,ms on 3-Long ($139.20$ tok/s), matching the $0.12$\,ms unrounded instrumented reduction in Table~\ref{tab:breakdown}, while $s=1$ maintains higher net throughput due to higher acceptance.

\FloatBarrier

\section{LongCat-Flash-Lite Concurrency, Refresh Stride, and Far-Page Elasticity}
\label{app:longcat}

\paragraph{LongCat-Flash-Lite concurrency.}
We trained \method{} on LongCat-Flash-Lite with Muon and AdamW on packed $128\text{K}$-token sequences. Under production DP8 attention and EP8 ($\text{attn\_tp}=1$), the allocator charges $39{,}424$\,B per target slot and $20{,}480$\,B per full GQA draft slot. PublicLong-64 draws $64\text{K}$--$128\text{K}$ prompts from 5-Bench and 3-Long (balanced across $8$ ranks up to $B=96$), and 5-Bench-64 uses its 5-Bench subset (up to $B=48$). Each request generates $512$ tokens ignoring EOS, timing global steps $11$--$60$ after aligned prefill with CUDA-graph replay ($0$ retractions across all measured points); baseline methods retain their native serving implementations while \method{} enables its incremental retrieval-signal ring and fused MLA/ring kernels.
At pool fraction $0.50$, target capacity per rank is $1{,}172{,}032$ slots for \method{} compared with $771{,}968$ for GPU HiDraft ($51.8\%$ higher), limiting GPU HiDraft to $B=72$ ($11{,}062.64$ tok/s) whereas \method{} sustains $B=96$ ($12{,}553.88$ tok/s at $s=1$, $12{,}559.43$ at $s=4$) and outperforms GPU HiDraft at matched $B=72$ ($11{,}162.76$ at $s=1$, $11{,}075.70$ at $s=4$). At fraction $0.55$, GPU HiDraft is limited to $B=80$ ($11{,}095.85$ tok/s), while \method{} reaches $12{,}693.10$ ($s=1$, $+14.4\%$) and $12{,}613.60$ ($s=4$, $+13.7\%$) at $B=96$; at matched $B=80$, $s=1$ matches GPU HiDraft ($11{,}081.96$ tok/s) while $s=4$ leads by $4.6\%$ ($11{,}601.78$ tok/s). At $0.70$, all methods fit $B=96$: \method{} reaches $12{,}674.26$ ($s=1$, $+4.4\%$) and $12{,}353.31$ ($s=4$, $+1.8\%$), compared with $12{,}134.41$ for GPU HiDraft and $11{,}193.33$ for Host HiDraft. On 5-Bench-64 (matched $B=48$), \method{} ($s=1/s=4$) achieves $8{,}980.39/8{,}996.53$ tok/s at $0.50$ (compared with $8{,}371.55$ GPU and $7{,}576.29$ Host), $8{,}512.51/8{,}984.59$ at $0.55$, and $8{,}910.57/8{,}907.00$ at $0.70$, delivering $+7.3\%/+7.5\%$ over GPU HiDraft at $0.50$, $+2.7\%/+8.4\%$ at $0.55$, and $+5.7\%/+5.6\%$ at $0.70$ ($2.7\%$--$7.3\%$ at $s=1$ and $5.6\%$--$8.4\%$ at $s=4$). Host HiDraft requires $22.17$, $25.55$, and $35.71$\,GiB/rank ($177.4$, $204.4$, and $285.7$\,GiB cluster pinned host RAM) across $0.50$, $0.55$, and $0.70$. In a separate TP8 $B=1$ $T=0.6$ diagnostic on 5-Bench, $\tau$ was $3.70$ for DFlash, $5.30$ for DFly2, and $5.55$ for \method{} ($s=1$).

\begin{table}[htbp]
\centering
\caption{Effect of refresh stride ($s=1$ and $s=4$) on LongCat-Flash-Lite. Mean Accept.\ reports single-request 5-Bench mean acceptance length, and Cluster Decode tok/s ($\times$AR) reports eight-GPU decode throughput on 5-Bench-64 ($B=48$) and PublicLong-64 ($B=96$) at pool fraction $0.50$ as in Table~\ref{tab:longcat3b}. With the incremental retrieval-signal ring enabled, $s=1$ matches $s=4$ within $0.2\%$ at fraction $0.50$ and exceeds $s=4$ at fraction $0.70$ ($12{,}674.26$ compared with $12{,}353.31$ tok/s).}
\label{tab:s4_appendix}
\small
\renewcommand{\arraystretch}{1.06}
\setlength{\tabcolsep}{4.5pt}
\begin{tabular*}{\textwidth}{@{\extracolsep{\fill}}lcccc@{}}
\toprule
\rowcolor{bandgray}\multicolumn{5}{@{}l}{\textit{LongCat-Flash-Lite \quad DP8 attention and EP8}} \\
\addlinespace[2pt]
\multirow{2}{*}[-2pt]{\textbf{Variant}} & \textbf{Mean Accept.} & \multicolumn{2}{c}{\textbf{Cluster Decode tok/s ($\times$AR)}} & \multirow{2}{*}[-2pt]{\textbf{Draft KV}} \\
\cmidrule(lr){2-2}\cmidrule(lr){3-4}
& \textbf{5-Bench} & \textbf{5-Bench-64} & \textbf{PublicLong-64} & \\
\midrule
\method{} ($s=1$) & 5.64 & 8{,}980.39 (2.03$\times$) & 12{,}553.88 (1.64$\times$) & $1.74$\,MiB \\
\method{} ($s=4$) & 5.53 & 8{,}996.53 (2.04$\times$) & 12{,}559.43 (1.64$\times$) & $1.74$\,MiB \\
\bottomrule
\end{tabular*}
\end{table}

\begin{table}[htbp]
\centering
\caption{Zero-shot inference-time far-page elasticity on LongCat-Flash-Lite MLA (same DP8 attention and EP8 deployment as Table~\ref{tab:longcat3b}, $s=1$; Table~\ref{tab:mla_ablation} uses TP8; fixed $1.74$\,MiB private draft KV across all budgets). Expanding the shared target-KV read budget from P8 to P16 or P32 increases 3-Long mean acceptance length ($+0.026$ and $+0.033$, both $95\%$ paired bootstrap intervals excluding zero) without retraining or additional private draft KV.}
\label{tab:mla_elastic}
\small
\renewcommand{\arraystretch}{1.06}
\setlength{\tabcolsep}{12pt}
\begin{tabular}{@{}lccc@{}}
\toprule
\textbf{LongCat-Flash-Lite MLA Far Pages (Slots)} & \textbf{5-Bench} & \textbf{3-Long} & \textbf{Overall $\tau$} \\
\midrule
P0 ($0$) & 2.99 & 2.46 & 2.56 \\
P2 ($128$) & 5.50 & 2.71 & 3.03 \\
P4 ($256$) & 5.61 & 2.75 & 3.09 \\
P8 ($496$, default) & 5.64 & 2.78 & 3.11 \\
P16 ($1{,}024$) & \textbf{5.65} & 2.81 & 3.14 \\
P32 ($2{,}048$) & \textbf{5.65} & \textbf{2.82} & \textbf{3.15} \\
\bottomrule
\end{tabular}
\end{table}